\documentclass[pdflatex,sn-mathphys-num]{sn-jnl}% Math and Physical Sciences Numbered Reference Style
\usepackage{graphicx}%
\usepackage{multirow}%
\usepackage{amsmath,amssymb,amsfonts}%
\usepackage{amsthm}%
\usepackage{mathrsfs}%
\usepackage[title]{appendix}%
\usepackage{xcolor}%
\usepackage{textcomp}%
\usepackage{manyfoot}%
\usepackage{booktabs}%
\usepackage{algorithm}%
\usepackage{algorithmicx}%
\usepackage{algpseudocode}%
\usepackage{listings}%
\usepackage{wasysym}%
\usepackage{bm}
\theoremstyle{thmstyleone}%
\theoremstyle{thmstyletwo}%

\theoremstyle{thmstylethree}%

\newcommand{\diag}{\ensuremath{\mathrm{diag}}}

\begin{document}

\title[Article Title]{A possible path towards intelligence}

%%=============================================================%%
%% GivenName	-> \fnm{Joergen W.}
%% Particle	-> \spfx{van der} -> surname prefix
%% FamilyName	-> \sur{Ploeg}
%% Suffix	-> \sfx{IV}
%% \author*[1,2]{\fnm{Joergen W.} \spfx{van der} \sur{Ploeg} 
%%  \sfx{IV}}\email{iauthor@gmail.com}
%%=============================================================%%

\author[1,2]{\fnm{Carlo A.} \sur{Trugenberger}}\email{ca.trugenberger@bluewin.ch}

\author[3,4]{\fnm{Tobias} \sur{Hartung}}\email{tobias.hartung@nulondon.ac.uk}
%\equalcont{These authors contributed equally to this work.}

\author[5]{\fnm{M. Cristina} \sur{Diamantini}}\email{cristina.diamantini@pg.infn.it}
%\equalcont{These authors contributed equally to this work.}

\author[6]{\fnm{Karl} \sur{Jansen}}\email{karl.jansen@desy.de}
%\equalcont{These authors contributed equally to this work.}

\affil[1]{\orgdiv{Division of Science}, \orgname{New York University Abu Dhabi}, \city{Abu Dhabi},\country{UAE}}

\affil[2]{\orgname{SwissScientific Technologies}, \orgaddress{\street{rue du Rhone 59}, \city{CH-1204 Geneva}, \country{Switzerland}}}

\affil[3]{\orgdiv{Computing}, \orgname{Northeastern University - London}, \orgaddress{\street{Devon House, St Katharine Docks}, \city{London}, \postcode{E1W 1LP}, \country{United Kingdom}}}

\affil[4]{\orgdiv{Khoury College of Computer Sciences}, \orgname{Northeastern University}, \orgaddress{\street{\#202, West Village Residence Complex H, 440 Huntington Ave}, \city{Boston}, \postcode{02115}, \state{MA}, \country{USA}}}

\affil[5]{\orgdiv{NiPS Laboratory and Department of Physics and Geology }, \orgname{University of Perugia}, \orgaddress{\street{via Pascoli 10}, \city{I-06100 Perugia}, \country{Italy}}}

\affil[6]{\orgdiv{Computation-Based Science and Technology Research Center}, \orgname{The Cyprus Institute}, \orgaddress{\street{20, Kavafi St.}, \city{Nicosia}, \postcode{2121}, \country{Cyprus}}}

%%==================================%%
%% Sample for unstructured abstract %%
%%==================================%%

\abstract{How neural architecture supports simultaneously coherent computation and associations between distant concepts remains an open question. We propose that one crucial ingredient of intelligence is a critical neural network, poised at a structural phase transition between an extremely recurrent (large-world) and a completely random (small world) architecture. We present a toy model of such a critical network and a biologically motivated information processing algorithm on it. We show that, in the critical region, the network self-organises as a random tiling of computational units of a characteristic scale, consisting of loop-rich regions combined with integrating long connections to distant regions. In this critical region, the spectral dimension of the network is in the range 2-2.22, corresponding to the measured diffusion dimension of the human connectome \cite{barzon}. We show that criticality leads to an optimal learning of both details and long-scale features and to a L\'evy jump distribution between conceptually distant attractors in thinking, a feature we identify with the creativity of intelligent systems. }


%%\pacs[JEL Classification]{D8, H51}

%%\pacs[MSC Classification]{35A01, 65L10, 65L12, 65L20, 65L70}

\maketitle

\section{Introduction}\label{sec1}

The large language models (LLMs) so popular today are based on the transformer architecture, which is fundamentally a deep layered network (see, e.g. \cite{shao}). Information flows through a stack of successive processing blocks, each combining attention mechanisms with feed-forward transformations. Although these systems are extraordinarily powerful, their underlying structure is typically acyclic: they do not contain many closed loops or recurrent circuits in their computational architecture. Instead, they rely on repeated matrix operations, vast parameter counts, and training on enormous datasets to extract statistical structure from language.

This differs substantially from the human brain, whose architecture is richly recurrent at multiple scales \cite{betzel, luo}. Neural circuits in the cortex contain abundant feedback loops together with long-range bidirectional pathways. This organisation is believed to support memory, generalisation, creativity and continual adaptation. In this sense, current LLMs should be viewed less as brain-like self-organising systems and more as highly optimised layered function approximators. Their success is undeniable, but it is our conviction that human-level general intelligence requires an architecture much closer to the organisation of biological brains, one in which occasional large conceptual jumps enable distant associations beyond the predominantly local steps of Gaussian exploration. 

For information processing, an architecture combining dense recurrent loops with long-range connections linking diverse regions is expected to combine detailed local computation with global integration, generalisation, and inference capabilities. Recurrent circuits support memory and iterative refinement, whereas long-range pathways enable coordination across specialised subsystems. The human cortex is organised in such a way that these complementary features coexist, the long-range pathways implemented by white matter axons \cite{barzon}. This coexistence most probably underlies its remarkable flexibility and the very idea of intelligence.

Experience across many physical systems shows that self-organisation becomes especially powerful near continuous or hybrid phase transitions \cite{goldenfeld, mukamel}. Such transitions provide a natural setting in which local interactions can generate large-scale organisation and rich collective dynamics.

In this paper we propose the thesis that one crucial ingredient of intelligence originates from a neural network operating near such a structural critical point. We stress that the critical point considered here refers to the connectivity of the network itself. The transition separates a lattice-like large-world phase, in which typical graph distances grow algebraically with network size, from a random small-world phase, in which they grow logarithmically. This is distinct from the ``edge of chaos", which concerns whether perturbations to neural activity decay or grow during temporal evolution or signal propagation through successive layers. Here, the network architecture is generated near a structural phase transition and subsequently held fixed during learning and inference; no tuning of the neural dynamics to the onset of chaos is required. We formulate a toy model of a network undergoing such a phase transition and show that its critical structure matches perfectly what was very recently measured for the human brain connectome, including the correct range of diffusion dimensions \cite{barzon}. 

In ordinary criticality the system becomes scale invariant at the transition, with a single diverging length. Hybrid criticality in the present model is different: it combines geometric loop order (large-world behaviour) on short scales with random, scale-free connectivity (small-world behaviour) on large scales and the transition occurs where the two length scales that characterise these regimes, the correlation length $\xi$ of the lattice defects and the Newman-Watts length $\ell_{\rm NW}$ \cite{newman} of the long-range links coincide. Here, a single characteristic scale survives and determines the ``optimal" admixture of two behaviours that are normally exclusive: large-world order on short scales, which supports local computation, and small-world connectivity on long scales, which integrates it. At this critical point there is a web of defect clusters whose total size diverges as a linear function of system size $N$. Here, the system retains the adaptability and rich collective dynamics of a scale-free state while keeping the structure that computation requires. 

We then use this critical network to construct a biologically motivated toy model of a nervous system. The model combines fast predictive coding inference (see, e.g. \cite{bogacz}), mediated by analogue ``electrical" signals through ``gap junctions" between neighbouring nodes \cite{connors, pereda}, with slow learning, during which discrete weights are adapted. The analogue nearest-neighbour couplings fix the inference Hamiltonian as the (negative) network Laplacian, giving structural properties a central role in both learning and thinking.

In particular, we show that hybrid criticality leads to a $O(1)$ learning time for both short- and long-wavelength features. It also leads to a heavy tailed L\'evy type distribution of jumps between learned patterns, allowing frequent transitions between widely different “ideas”. We suggest that this ability to connect distant patterns may capture the fundamental aspect of creativity. Of course, these results capture only some of the consequences of operating near criticality. Exploring their full scope requires implementing the model and systematically testing its inference and learning capabilities, which we plan to do in an upcoming publication.

Despite major advances in neuroscience and artificial intelligence, there is still no widely accepted toy model of brain architecture comparable to the Ising model in physics. We possess many successful partial models: recurrent neural networks capture feedback dynamics, spiking models describe temporal signaling, connectome studies map anatomical wiring. Yet each isolates only one aspect of the brain. No simple, explicit and tunable framework has emerged that simultaneously captures recurrent loops and critical collective dynamics within a single microscopic architecture. We suggest that the present model, while admittedly not realistic for a biological brain, still captures the essential combination of structures that encapsulate the essence of intelligence. 

\section{Abstractions of properties and behaviours}\label{sec: abstraction}
The aim of this work is not to provide a faithful representation of a biological brain but to develop a toy model architecture akin to the Ising model in physics. As such, the construction constraints and model behaviours we wish to capture are inspired by biological, chemical, and physical processes observed in biological brain matter and daily life, but need to be lifted to a level of abstraction that is accessible within the practical constraints of an effective toy model. In this section, we will therefore describe these abstractions and their relationship to biological brains.

%\todo{I am very poorly adding references below, so there will need to be a pass for that (TH)}

\begin{figure}[ht]
\centering
\includegraphics[width=1\textwidth]{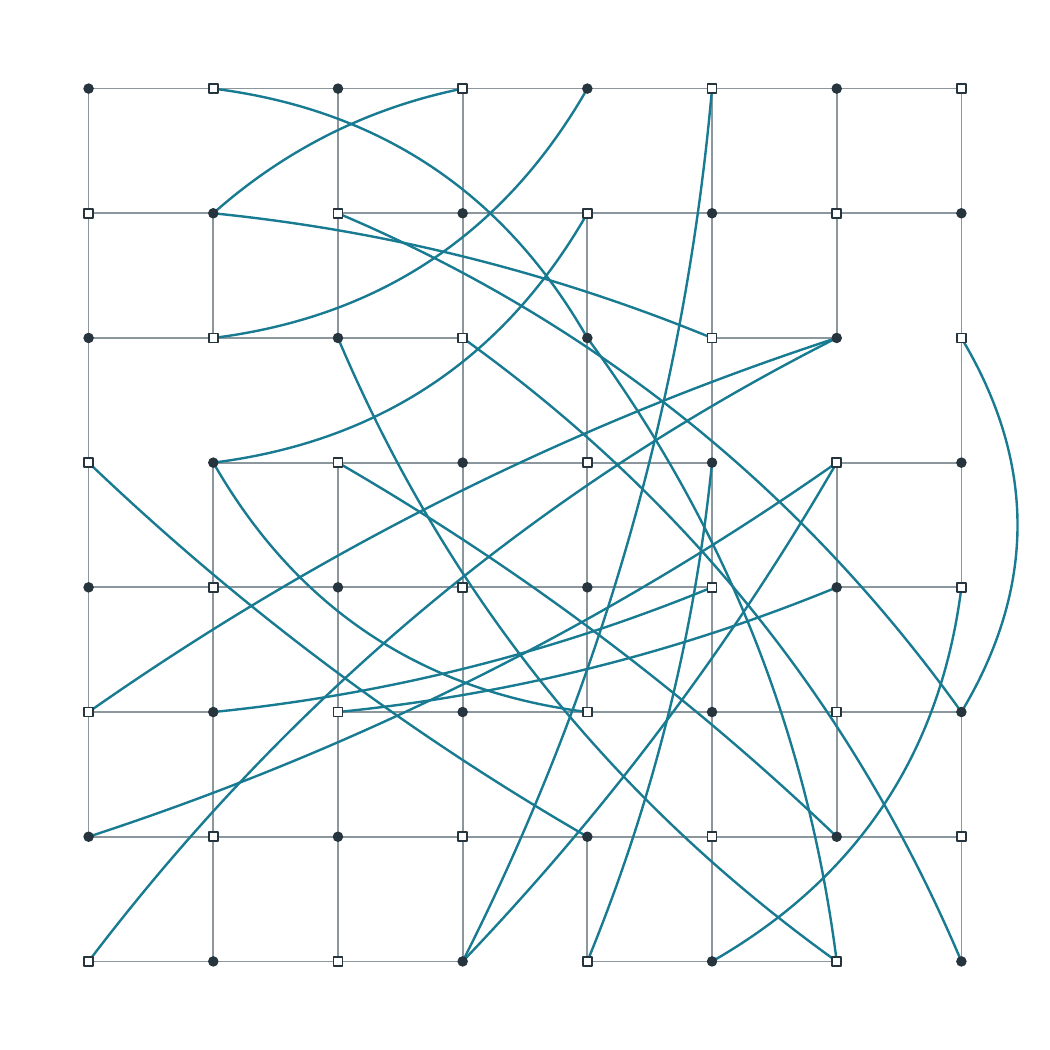}
\caption{Schematic configuration of a sub-critical network at finite coupling. Square loops combine with long pathways between distant regions of the network.}\label{figone}
\end{figure}

\paragraph{Locality and structure} 
Neurons interact with each other through ``synapses'' and ``gap junctions'' which have limited physical size. Neurons therefore can only interact directly with their local neighbourhood. We will consider a graph model in which neurons are vertices and edges introduce this adjacency structure. Furthermore, high-resolution diffusion tensor imaging in five species of primates,  including humans~\cite{doi:10.1126/science.1215280}, has shown that the structure of the cortex is similar to the folding of a two-dimensional sheet of parallel neuronal fibers that cross at right angles. Abstractly, this means a model should reproduce a network similar to a square lattice with some long-range connections being possible due to the folding bringing regions far apart in the lattice physically close to another. An example of such a network is shown in \autoref{figone}. The number of such long-range connections is related to the fractal nature of the network which we will track through the spectral dimension. Having too few long-range connections, i.e., working with a square lattice, implies that the spectral dimension is $2$ while having too many long-range connections leads to an infinite spectral dimension. This is related via the Hausdorff dimension to the diffusion dimension which has been measured for the human connectome~\cite{barzon} indicating that a similar structure to \autoref{figone}, with spectral dimension slightly above $2$, corresponds to an observed connectome property. The toy model we propose not only achieves a spectral dimension in the correct range, but we will also show that spectral dimensions too small or too large have significant impact on the ability for the network to learn, which is why we consider this an essential structure for a toy model to capture.

\paragraph{Chemical synapses and gap junctions} 
We consider two communication channels between neurons that are typical of nervous systems; (chemical) synapses and (electrical) gap junctions~\cite{connors,pereda}. Neurons carry an electric internal state called ``membrane potential''. The electrical gap junctions carry a current proportional to the membrane potential difference of the connected neurons. If the membrane potential reaches a threshold, then the neuron activates with a binary ``spike event'' transmitted via (chemical) synapses. Synapse weights are adjusted during learning phases of the brain but a mechanism to set these weights with precision seems to be missing. Thus, because the synapse weights need to update rapidly when they are supposed to, but also remain stable when they are not supposed to be updated, there are abstractly only a small discrete number of possible synapse weights~\cite{MONTGOMERY2004744} although biologically there would be a distribution around these values. Contrary to standard machine learning approaches, we posit that a toy model should incorporate synaptic weights selected from a finite set and carry binary synaptic signals as the primary means of information processing since chemical synapses seem to dominate in adult mammalian brains~\cite{connors}. 

\paragraph{Errors and learning}
EEG data seems to indicate that brain activity follows when an error has been detected, with different types of error responses based on the type of error. This is seen to indicate an error monitoring system in the anterior cingulate cortex~\cite{https://doi.org/10.1111/j.1469-8986.2010.01049.x}. We introduce an abstraction to this monitoring system by introducing a set of neurons that have an internal error channel comparing their actual state, as well as local information these neurons have access to via synapses and gap junctions, to their expected state. A mismatch therefore encodes an error which triggers brain activation attributed to learning. The abstract learning process consequently aims to minimise this error state. 

\paragraph{Sensory input}
Clearly, sensory input is a very complicated interaction of various physical, chemical, and biological processes that differ greatly based on the sensory input to be received. Our abstraction considers that these processes need to interface with a central nervous system in such a way that certain neurons are activated or deactivated based on the sensory input. For example, we do not aim to model how light passes through the eyes to eventually activate the optical nerve. Instead, we assume that visual input causes specific neurons to activate in the form of a specified external input. As an abstract interface, this fixed sensory input is projected via a fixed matrix onto the network and a trainable return mapping to the sensory channels encode the trainable error processing of sensory data. This return mapping may violate the locality assumption at the sensory interface level for model simplicity as it allows for error calculations returning to the explicit input via a trainable return map rather than propagating the sensory input through the trainable network to the error-processing neurons. 

\paragraph{Inference and energy}
While the brain is processing information, its energy demands rise in the affected regions~\cite{Bruckmaier6801}. Physically this makes sense from an energy minimisation perspective. The brain at rest wants to be in an energy-minimal state. Once a task is presented to the brain through a change in sensory input, the new state of the brain is at a higher energy state and inference happens through the corresponding energy minimisation given the new sensory data. Such a process should also relate to the error channels as new sensory data would increase those internal error states. Our abstraction is to posit a Hamiltonian formulation combining internal error channels and sensory error channels that drive the dynamics -- and thus information processing -- on the network. In essence, inference happens because the new information increases the internal/sensory errors that will then be minimised during the inference task, i.e., the brain infers by finding a state that is maximally consistent with the sensory data and its own trained structure which is encoded by minimising the energy of the associated error channels. 

\paragraph{Coherent thought and creativity}
We posit that thought can be seen abstractly in a toy model by the state evolving dynamically under noise. Coherent thought is then abstractly captured by the state remaining in a small region of the state space for an extended period of time. Creativity, on the other hand, is associated with the ability to connect distant regions of the state space. Hence, the toy model should capture attractive basins in state space, corresponding to learned patterns, and the state remaining in those basins representing coherent thought while transitioning between these attractive basins captures creativity.

\section{Critical networks}\label{sec2}

\begin{figure}[ht]
\centering
\includegraphics[width=1\textwidth]{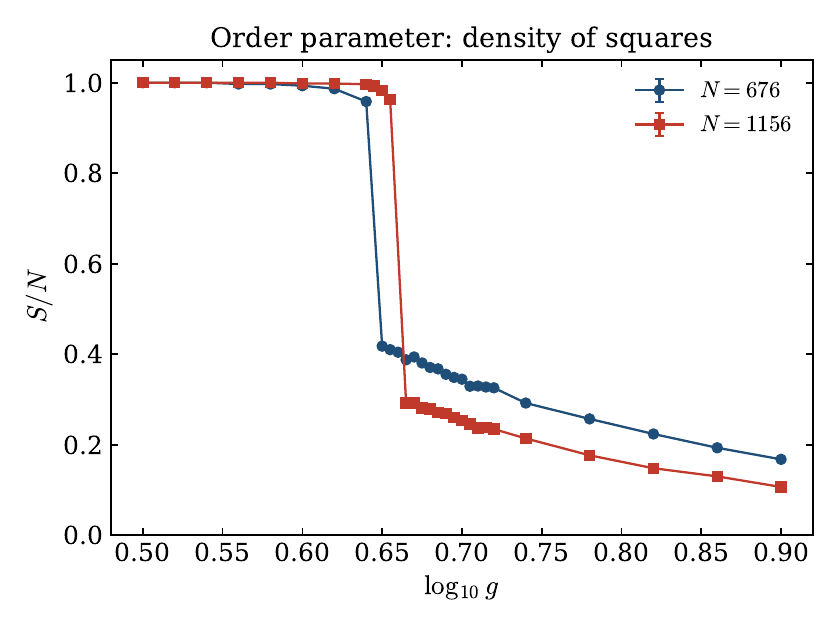}
\caption{The density of square loops as a function of the dimensionless coupling constant. }\label{figtwo}
\end{figure}

The model we propose here is driven by the combinatorial Ollivier-Ricci curvature of the network \cite{ollivier} (see Methods) and was introduced in \cite{tru} (see \cite{trurev} for a review) for an entirely different purpose. It is based on 4-regular quasi-convex graphs, and it exhibits a phase transition from a random phase (small world) to a geometric phase (large world) generated by the condensation of square loops when the dimensionless coupling (playing the same role as a temperature) is decreased. Regular random graphs at high coupling have extremely sparse loops while the ground state at zero coupling is a flat square lattice with the maximal square loop density $S/N=1$, where $S$ is the total number of squares and $N$ is the total number of vertices. The order parameter $S/N$ as a function of increasing coupling $g$ is shown in Fig.\ref{figtwo}, displaying the architectural phase transition of the network at a critical coupling. The combination of smooth behaviour of the upper and lower branches with an intermediate jump is typical of hybrid phase transitions in constrained network models \cite{park,mukamel}. The jump in Fig. \ref{figtwo} marks the end of the ordered branch in a heating scan. The thermodynamic transition at the critical state lies on the jump, as we show below. 

Schematically, the shape of near-critical networks is shown in Fig. \ref{figone}. Local recurrent loops are intertwined with long pathways connecting distant regions, exactly as implemented by white matter axons in the human cortex \cite{barzon}. 

In continuous phase transitions of statistical mechanics models, there is one single length scale determining the equilibrium configurations, the correlation length governing the exponential decay of the connected correlation function of the local order parameter. This diverges at the critical point, leaving scale-free fluctuations there. 

In the present network statistical model, instead there are two relevant scales. The first is the same correlation length $\xi$, obtained here by considering $\langle \left( S_i-\bar S\right) \left( S_j-\bar S\right)\rangle / \sigma^2(S) $, where $S_i$ denotes the number of square loops based on vertex $i$, $\bar S$ is the average number of square loops and $\sigma^2(S)$ its variance, as a function of the graph distance $d$ between vertices $i$ and $j$. This can be expressed asymptotically at large $d$ as $\propto {\rm exp}(-d/\xi)$ where $\xi$ is the correlation length. This length describes the typical size of ``hole" defects consisting of regions of vertices with missing squares. Above this scale, the network appears homogeneous. 

The second is the Newman-Watts length \cite{newman} $\ell_{\rm NW}=(4\rho)^{-1/2}$, where $\rho$ is the fraction of vertices touched by an edge that is not in a square. Therefore, $\rho^{-1/2}$ measures the typical distance one can travel on the original lattice before encountering a shortcut endpoint; the factor 4 in the definition is the standard normalisation. 

\begin{figure}
\centering
\includegraphics[width=1\textwidth]{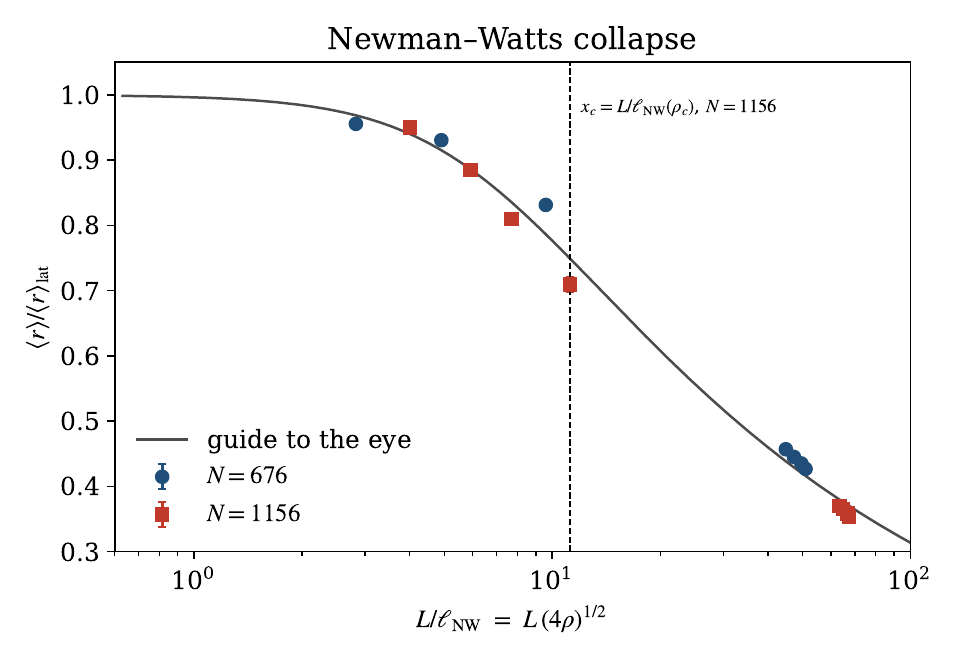}
\caption{The Newman-Watts collapse of the mean geodesic distance for $N=676$ and $N=1156$, showing the scale-free universality of the long connections dynamically generated by the model.}\label{figthree}
\end{figure}

The length $\ell_{\rm NW}$ is defined here as if the long connections were the shortcuts of the Newman–Watts network, placed at random, with no preferred length, on an otherwise intact lattice. In the present model this is not a priori guaranteed. The long-range links are not added randomly by hand; they are generated by the dynamics, each one at the price of a square, and their endpoints must sit at lattice defects. They could therefore have inherited a structure of their own, which could have introduced a preferred length in the long-range connectivity. The test is the one Newman and Watts devised for their model \cite{newman}: if the long-range links are scale-free, the mean geodesic distance $\langle r \rangle$ of networks of different size $N$ must depend on $N$ and $\rho$ only through the single scaling combination $L/\ell_{\rm NW}$, with $L = N^{1/2}$ the linear size. Therefore, plotting $\langle r \rangle /\langle r \rangle_{\rm lat}$ against $L/\ell_{\rm NW}$ should collapse all sizes onto one single universal curve. Fig. \ref{figthree} shows this collapse for two different Monte Carlo runs each for $N = 676$ and $N = 1156$. The long-range connectivity that the model builds for itself is thus of the pure scale-free Newman–Watts type (small-world behaviour). 

\begin{figure}
\centering
\includegraphics[width=1\textwidth]{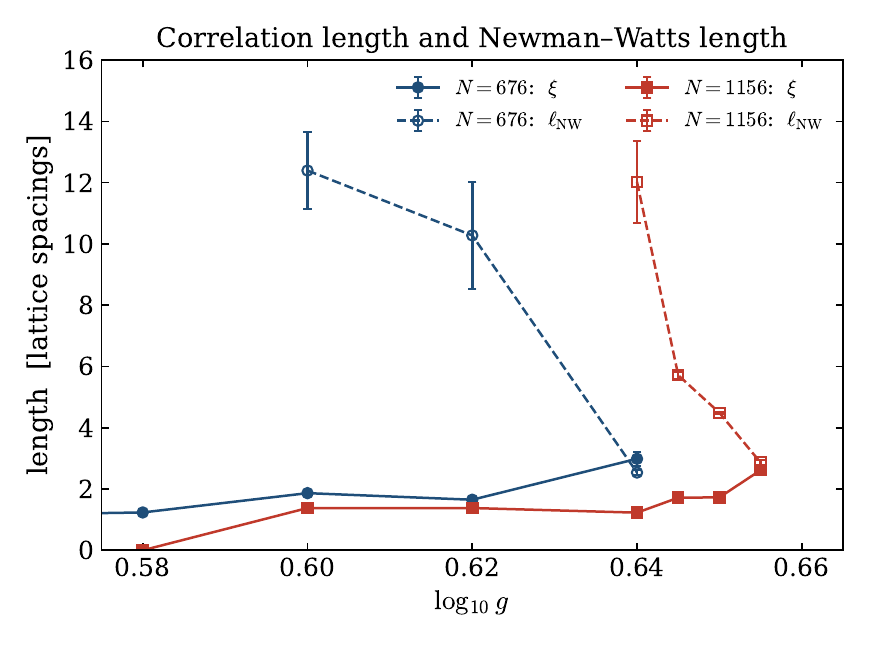}
\caption{The two characteristic scales coincide at the phase transition, so that only one scale survives.}\label{figfour}
\end{figure}

The phase transition takes place when the two scales coincide, $\xi \simeq \ell_{\rm NW} \simeq 3$ as shown in Fig. \ref{figfour}. At this point only one scale survives. Note that this unique scale at the transition is universal, independent of network size $N$. 

The transition for $N=1156$ is marked by a vertical dashed line on the Newman-Watts collapse curve Fig. \ref{figthree}: for this $N$, the typical distance between long integrating connections is $\simeq (1/11)$ of the system length $L$ and this reduces the mean distance to 70\% of its lattice value. 

\begin{figure}
\centering
\includegraphics[width=1\textwidth]{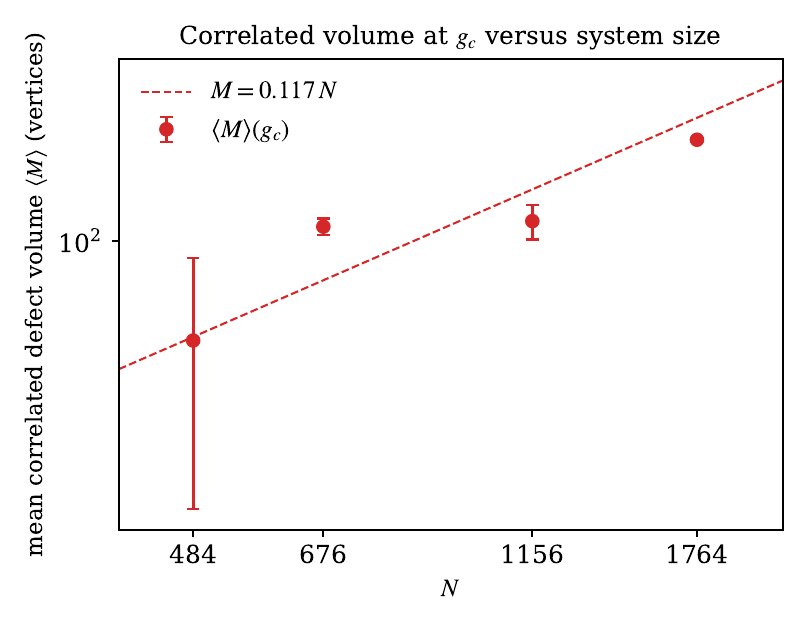}
\caption{The divergence of the typical defect cluster size $\langle M \rangle$ with system size at the transition. }\label{figadd1}
\end{figure}

Approaching the transition, the number of defects, vertices with less than four squares based on them, increases. There are four types of these: vertices with three squares and a hexagon, vertices with two squares and a long jump, vertices with one square and two long jumps and random vertices with no squares and four long jumps. These defects aggregate into clusters of a typical characteristic size $\langle M \rangle$, the mass-weighted mean cluster size of percolation theory, $\langle M \rangle = \sum M^2/\sum M$, where $M$ is the size (number of vertices) of the clusters in the distribution. The point where the two length scales coincide lies actually at a value of $S/N$ on the jump of the hybrid transition and the clusters there are metastable. To fully implement critical networks, therefore one should fix the defect fraction at the corresponding value. Criticality of the hybrid transition is then seen in the divergence of the typical cluster size at this point with system size, as shown in Fig. \ref{figadd1}. 

\begin{figure}
\centering
\includegraphics[width=1\textwidth]{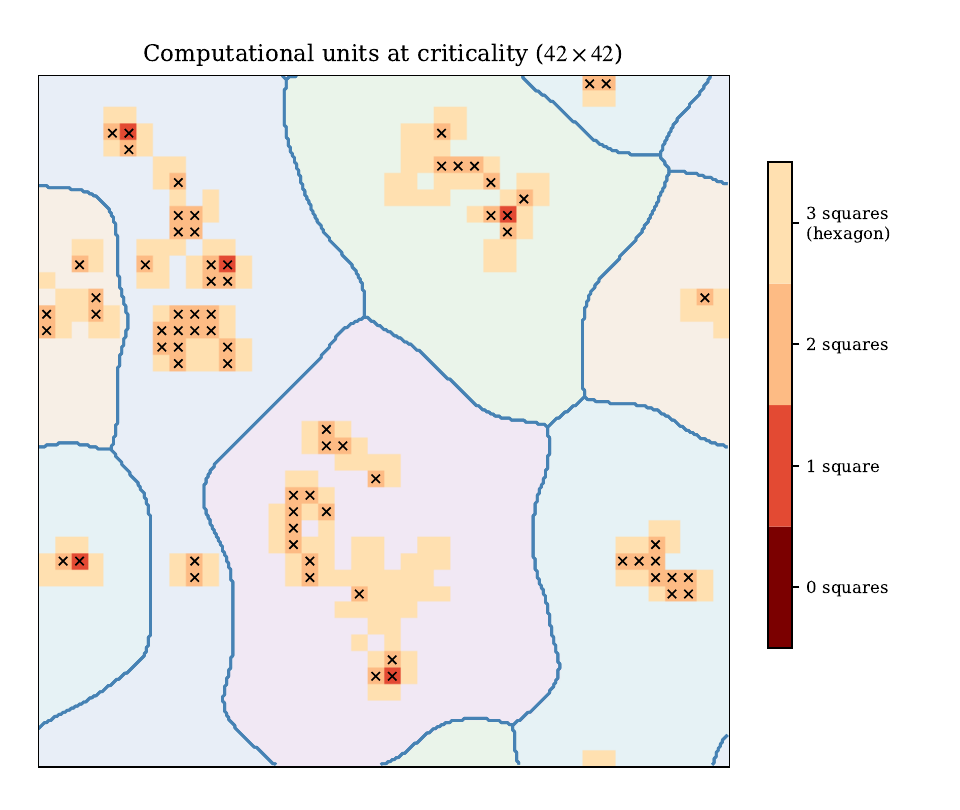}
\caption{The Voronoi cluster tessellation of a critical 42 x 42 network. Vertices with one or more long jumps to distant regions are indicated by a cross.}\label{figadd2}
\end{figure}

The Voronoi cluster tessellation (see, e.g. \cite{aurenhammer}) defines the ``computational units" of the critical network: patches comprising recurrent regions dense in loops, each containing a defect cluster with long integrating connections to distant regions. This tessellation is shown in Fig. \ref{figadd2}., 

In each unit the loops provide the structure needed for computation, the jumps provide the framework for integrating the results of local computations over the whole network. Local loop structure and global integration are thus organised at one and the same scale. The size of the basic computational unit is always about 10\% of the network size. 

Admittedly, a regular network with only square loops (triangles and pentagons are suppressed in this model) is not a realistic model of the brain. Universality near criticality, nevertheless offers a reason why such a model may still capture essential features of brain network organisation: systems with very different microscopic structures can share the same large-scale critical behaviour. In this sense, our model could play a role analogous to that of the Ising model, whose relevance extends far beyond the particular microscopic system it describes. In particular, we would like to stress that the structural organisation of the critical brain is indeed very reminiscent of that one of the human connectome \cite{vandenheuvel}. 

\section{Information processing on a critical network}\label{sec3}

We propose that the neural network of the human brain operates near criticality and belongs to the same universality class as the model introduced in the previous section. This provides the architecture; now we have to formulate a model of how information is processed and stored in this network. 

To this end we introduce a predictive-coding model in which the network predicts the sensory input and uses the mismatch between prediction and observation to correct its internal state. This process operates on two distinct time scales. During fast inference, neuronal activity adjusts at fixed synaptic weights to reduce prediction errors, forming an internal representation of the input. During slow learning, the synaptic weights adapt across successive presentations. The details of the model can be found in Methods; here we review the main ideas. 

The model combines two biologically motivated 
ingredients: continuous ``membrane potentials" describing the internal state of a vertex (neuron in biology) and binary spikes generated when the summed input signal exceeds a threshold. Correspondingly, edges carry two channels of communication between vertices/neurons; on one side ``chemical synapses" transmitting the spikes, and on the other side electrical ``gap junctions" carrying currents proportional to the potential differences at the endpoint vertices. Note that both types of channels are typical of nervous systems \cite{connors,pereda}. 

The critical network is the internal ``brain" reservoir; there are additionally $M$ sensory channels randomly coupled to the internal network and $M$ trainable comparator channels to compute the representation errors. We formulate the dynamics through a Hamiltonian,
\begin{equation}
\mathcal{H}
=
\frac{1}{2}
(\boldsymbol{\varepsilon}^{x})^{\mathsf T}
\Pi_x\boldsymbol{\varepsilon}^{x}
+
\frac{1}{2}
(\boldsymbol{\varepsilon}^{s})^{\mathsf T}
\Pi_s\boldsymbol{\varepsilon}^{s},
\label{eq:main_prediction_energy}
\end{equation}
which measures two prediction errors. Each neuron, both internal and comparator, computes its expected value given the state of all other internal and sensory neurons and compares it with the value it currently holds. The differences form the internal error vector $\boldsymbol{\varepsilon}^{x}$ and the sensory error vector $\boldsymbol{\varepsilon}^{s}$, which compares the input with its reconstruction from the network state. Minimising their combined cost favours internal representations that are consistent with both the input and the network's learned interactions. 

In nervous systems, gap junctions dissipate on each edge an energy proportional to the square of the Ohmic current per unit time \cite{pernelle}. When summed over the network, this gives a quadratic form in the continuous membrane potential vectors with the (negative) graph Laplacian as operator. Since internal errors are membrane potentials measured with respect to their predicted values, it is natural to model the quadratic coupling penalising these errors (often called the precision matrix) as 
$\Pi_x=\beta L+\mu I$, where $L$ is the negative graph Laplacian, $\beta$ sets the coupling strength and a small positive $\lambda$ controls the uniform mode and acts as a regularisation. The precision for the sensory errors is chosen as independent channel noise, $\Pi_s={\rm diag} \left( 1/\sigma_1^2, \dots, 1/\sigma_M^2\right)$. 

At fixed synaptic weights, inference is described by the relaxation of the continuous membrane variables towards a minimum of $\mathcal{H}$. Learning, subsequently modifies the chemical weights through discrete stochastic steps whose probabilities depend on presynaptic activity and local error signals. Information about the current input is thus represented in neuronal activity, while information retained across presentations
resides in the synaptic couplings.

\section{From network criticality to L\'evy-like thought}

The network’s architecture governs information processing through the Laplacian precision matrix, which determines how internal prediction errors are weighted. We now describe how network criticality crucially shapes both the learning process and the subsequent dynamics of thought. Our treatment here is analytical, relying on tractable approximations; a full numerical investigation of the inference and learning dynamics will be presented in a forthcoming publication.

To this end we consider the spectral density $\rho (\lambda)$, i.e. the relative quantity of eigenvalues in an interval $d\lambda$ at $\lambda$ divided by the total number $N$ (see Methods). Its scaling with $\lambda$ defines the spectral dimension $d_s$ of the network,
\begin{equation}
    \rho (\lambda) \simeq \lambda^{d_s/2-1} \ ,
\end{equation}
for $\lambda \to 0^+$ in the infinite network limit $N\to \infty$. For a regular lattice network with the maximal quantity of loops the spectral density is constant, $\rho(\lambda) = 1/4\pi$, which implies $d_s=2$. For a random network, the spectral dimension becomes infinite, $d_s = \infty$. Neither permits information processing or thought if internal errors are weighted by the graph Laplacian.  

The inference problem arises because, in presence of too many loops in the regular configuration, the average relaxation time of the network diverges due to $d_s = 2$. In the opposite case of a random configuration, instead, relaxation is finite due to a spectral gap but the features that can be learned are random, with no hierarchical structure nor correlation between them (see Methods).

If sensory inputs are clamped and the system is operated in a noisy environment at a temperature $T$, it becomes a sampler of its own learned patterns, which we define as ``thinking". The network's membrane potentials will spend time in an attractor basin and occasionally wander to other ones. The problem with the maximal loop configuration is that its abundant soft modes cause a logarithmically divergent (in $N$) average fluctuation, so that long wave-length attractors cannot remain localised, which prevents coherent thought  processes. In the random case, the spectral gap removes these soft modes but delocalisation is encoded in the possible patterns, which are random themselves.

\begin{figure}
\centering
\includegraphics[width=1\textwidth]{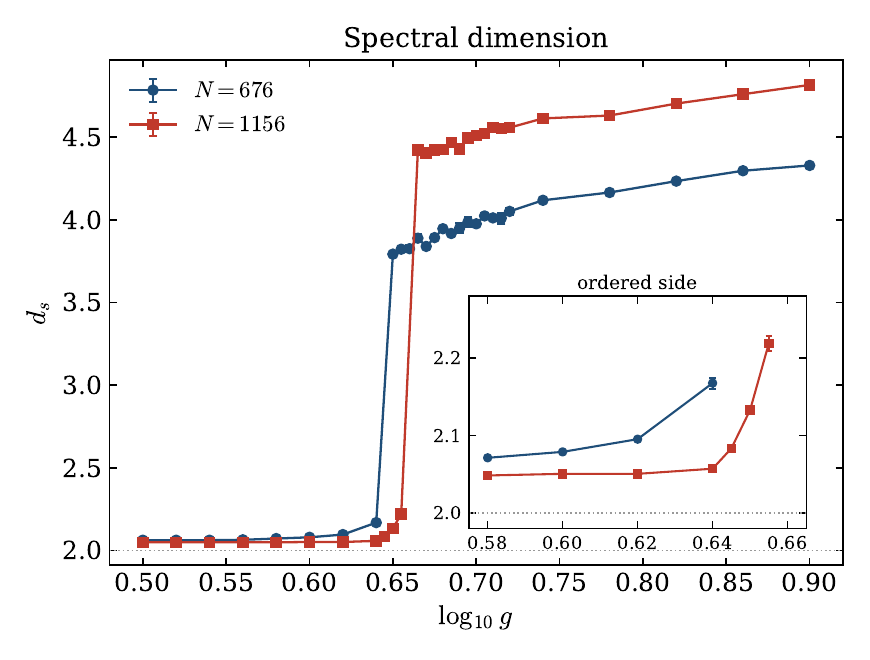}
\caption{The spectral dimension as a function of the coupling $g$; inset: the near-critical region where $d_s$ spans the range 2-2.22.}\label{figfive}
\end{figure}

Contrary to these extreme behaviours, in the critical region, the spectral dimension of the network is larger than 2, as shown in Fig. \ref{figfive}, guaranteeing both finite average inference times and finite fluctuations when operating in a noisy environment with clamped sensory input. It is noteworthy that the range 2-2.22 obtained here for the critical neighbourhood corresponds exactly to the measured diffusion dimension of the human connectome, although the dimension obtained from return probabilities are slightly higher \cite{barzon}.

A spectral dimension slightly higher than two has also an important consequence for thought: it strongly influences the distribution of jump distances between attractors. This is of course also impacted by the distribution of barrier heights in the energy landscape, which is non-universal. However, a mild assumption that soft modes have slightly more favourable barriers, as is typically the case, leads to the conclusion that jump distances have a heavy-tailed distribution in the basin of attraction of a L\'evy-stable distribution (see Methods), which we would like to identify with the ``creativity" of a critical network.

\section{Methods}\label{sec11}

\subsection{Combinatorial curvature and the network statistical model}

The network statistical model is defined by the partition function
\begin{equation}
{\cal Z} = \sum_{GE} {\rm e}^{-{1\over g} H} \ ,
\label{meeqone}
\end{equation}
defined over the graph ensemble $GE$ of 4-regular, quasi-convex graphs. Quasi-convex graphs are those for which loops can share at most one edge; actually we will demand this ``loop hard core condition" only on short loops, triangles, squares and pentagons. $g$ is the dimensionless coupling constant, playing the same role as a ``temperature" and the Hamiltonian is given
\begin{equation}
H=-4 \sum_{i\in G}\kappa(i) = -4 \sum_{i\in G}\sum_{j\sim i} \kappa (ij) \ .
\label{meeqtwo}
\end{equation}
Here $i$ denotes the vertices of graph $G$, $\sim i$ denotes the nearest neighbours to vertex $i$, $\kappa (ij)$ is the Ollivier-Ricci curvature of edge $(ij)$ \cite{ollivier} and $\kappa (i)$ the corresponding Ollivier-Ricci scalar curvature at vertex $i$. 

The Ollivier construction implements for graphs the geometric idea of Ricci curvature in the continuum. This measures if infinitesimal balls around a point shrink or expand when they are parallel-transported in a given direction, the first case corresponding to positive curvature and the second to negative curvature. On graphs, one considers uniform probability distributions on nearest-neighbour balls around two vertices at the ends of an edge. If there is no way to transport the uniform probability distribution from one ball to the other so that the probability-weighted distance is smaller than 1, the combinatorial curvature is negative, otherwise it is positive (or zero if the minimal weighted distance is exactly one) \cite{ollivier}. 

This definition is very intuitive but also very cumbersome to work with for general graphs, since it requires solving an optimisation problem at each vertex. Fortunately, for the graph ensemble we are considering it simplifies substantially \cite{kelly},
\begin{equation}
\kappa (ij) = \frac{\triangle_{ij}} {4}-\left[1-\frac{2+\triangle_{ij} +\square_{ij}}{4}\right]_+ - \left [1-\frac{2+\triangle_{ij} +\square_{ij} +\pentagon_{ij}}{4}\right]_+ \ .
\label{orcr}
\end{equation}
where $\triangle_{ij}$, $\square_{ij}$ and $\pentagon_{ij}$ are the numbers of triangles, squares, and pentagons based on edge $(ij)$ and
the subscript ``+'' is defined as $[\alpha]_+ = {\rm max} (0, \alpha)$. This allows to write the Hamiltonian of the statistical network model as a sum of a global and a local term,
\begin{eqnarray}
H &&= H_{\rm global} + H_{\rm local} \ ,
\nonumber \\
H_{\rm global} &&= 16 \left(  N - {9\over 8} \triangle - \square- {5\over 8} \pentagon \right) \ ,
\nonumber \\
H_{\rm local} &&= 2 \sum_{(ij) \in E_1} \left( (\triangle_{ij} + \square_{ij} ) - 2 \right) 
\nonumber \\
&&+ 2 \sum_{(ij) \in E_2} \left( (\triangle_{ij} + \square_{ij} +\pentagon_{ij}) - 2 \right) \ ,
\label{globallocal}
\end{eqnarray}
where $\triangle$, $\square$ and $\pentagon$ are the total numbers of triangles, squares and pentagons on the graph and $E_1$ and $E_2$ are the ensembles of edges for which the respective summands are strictly positive. 

It can be shown that triangles and pentagons are dynamically suppressed \cite{kelly}. Therefore, for practical purposes one can use bipartite graphs and set $\triangle_{ij}=0$, $\pentagon_{ij}=0$ for all edges $(ij)$. 

\subsection{Information processing model}

To describe how information is processed and
stored, we must supplement the network structure with dynamical variables, an objective that their evolution seeks to minimise, and a rule for adapting the couplings. We take the objective to be the reduction of prediction errors: the network should form an internal state consistent with both its critical interactions and the sensory information it receives. This is the organising principle of the predictive-coding model considered here. Information processing corresponds to the rapid adjustment of neuronal
activity, whereas learning corresponds to the slower modification of synaptic weights. The latter stores regularities encountered across
successive inputs.

We propose a minimal model motivated by the biological distinction between spike-mediated chemical communication and electrical
coupling through gap junctions measuring the potential difference between adjacent neuron continuous membrane potentials . These ingredients play different roles: membrane potentials are continuous dynamical variables, chemical synaptic
weights are discrete adaptive couplings, and electrical connections introduce the graph Laplacian into the error functional. The graph is held fixed during inference and learning; its preparation near criticality is the structural input to the present model.

Consider a network with $N$ vertices, which we shall call neurons, and the adjacency matrix $A$. 
Each neuron $i$ carries a dimensionless membrane
potential $u_i \in {\mathbb R}$. In a
discrete time bin, its transmitted chemical signal is represented by
\begin{equation}
 x_i=\Theta(u_i-\tau)\ , \qquad x_i\in\{0,1\}\ ,
 \label{eq:spikes}
\end{equation}
where \(\tau\) is a firing threshold. This binary variable records a spike event; it is not a continuous firing amplitude. Electrical connections, in contrast, can transmit continuous voltage differences

Each edge carries weights \(W_{ij}\). We impose \(W_{ij}=W_{ji}\), with \(W_{ii}=0\), as a simplifying assumption; chemical synapses need
not be symmetric biologically. To represent finite synaptic resolution, we restrict the adaptive weights to a finite set
\begin{equation}
 W_{ij}\in\Omega \ ,\qquad
 \Omega=\{q_{\min},q_{\min}+\delta,\ldots,q_{\max}\}\ .
 \label{eq:weights}
\end{equation}
These discrete levels are also a model assumption, 
biological synapses do not need to possess identical equally spaced strength levels.

Sensory channels are labelled by \(a=1,\ldots,M\), and their input is
\(\bf{s}_a\in\{0,1\}^{M}\). A fixed matrix \(B\) projects this input onto the internal network, while a trainable matrix \(C\) maps neuronal spikes back to the sensory channels. The entries of both \(B\) and \(C\) are also chosen from \(\Omega\), but \(B\) is not adapted. 

We define
\begin{equation}
 \bm{h}=W\bm{x}+B\bm{s}\ ,
 \label{hform}
\end{equation}
and we consider the predictions 
\begin{eqnarray}
 \widehat{\bm{u}}&&=f(\bm{h})\ ,
 \label{predxitionu} \\
 \widehat{\bm{s}}&&=C\bm{x}\ ,
 \label{predictions}
\end{eqnarray}
where the smooth function \(f\) acts componentwise. The first prediction
is the membrane state expected from recurrent and sensory drive; the second is the sensory input reconstructed from the neuronal state.
The corresponding errors are
\begin{eqnarray}
 \varepsilon_x&&=\bm{u}-f(W\bm{x}+B\bm{s})\ ,
 \label{xerror}
 \\
 \varepsilon_s&&=\bm{s}-C\bm{x}\ .
 \label{serror}
\end{eqnarray}

We posit that inference and learning seek to minimise the same energy function of the prediction errors,
\begin{equation}
{\cal H} =\frac12(\varepsilon_x)^{\mathsf T}\Pi_x\varepsilon_x
  +\frac12(\varepsilon_s)^{\mathsf T}\Pi_s\varepsilon_s \ .
 \label{eq:objective}
\end{equation}
The positive-definite matrices \(\Pi_x\) and \(\Pi_s\) are often called precision matrices. 

For independent sensory noise with channel variances \(\sigma_a^2>0\),
we take
\begin{equation}
 \Pi_s=\diag(\sigma_1^{-2},\ldots,\sigma_M^{-2})\ .
 \label{eq:sensoryprecision}
\end{equation}
A mismatch on a reliable sensory channel carries a greater cost than the same mismatch on a noisy channel.

The structure of the network enters via the electric gap junction couplings. Ohm's law implies that an electric current $\propto (u_i-u_j)$ passes through edge $(ij)$ when there is a potential difference at the two endpoints. The power dissipated by these currents is 
\begin{equation}
P \propto \sum_{(ij)} \left( u_i -u_j \right)^2 = \sum_{i,j} u_i L_{ij} u_j \ ,
\label{power}
\end{equation} 
where 
\begin{equation}
L = D - A\ , \qquad D= 4I \ ,
\label{laplacian}
\end{equation}
is the negative Laplacian matrix of our 4-regular network. Thus a graph Laplacian follows directly from electrical coupling \cite{pernelle}. 

In the present predictive-coding model, it is natural to use this form to couple the
internal errors, which are membrane potentials measured with respect to a prediction, 
\begin{equation}
 \Pi_x=\beta L+\mu I\ ,
 \label{eq:internalprecision}
\end{equation}
where $\beta>0$ parametrises the coupling strength and $\mu >0 $ is a regularisation parameter. 
For a connected graph, let
\(0=\Lambda_1<\Lambda_2\leq\cdots\leq\Lambda_N\) be the eigenvalues
of \(L\). We will choose this regularisation parameter such that 
\begin{equation}
 0<\mu\ll\beta\Lambda_2
 \label{eq:regularizer}
\end{equation}
so that it controls the uniform mode while only weakly perturbing the non-uniform modes
of a finite network. This is a finite-size prescription: if the spectral
gap closes with increasing \(N\), \(\mu\) must decrease accordingly
to preserve the same separation of scales.

\subsubsection{Fast inference at fixed synaptic weights}

During a sensory presentation, the synaptic weights are held fixed and the membrane state relaxes towards a local minimum of ${\cal H}$. To define the continuous relaxation precisely, first replace the hard threshold in Eq.~\eqref{eq:spikes} by a smooth activation,
\(\bm{x}=\phi(\bm{u})\). This is a continuous approximation to the spiking model. With a positive relaxation coefficient \(\Gamma\), set
\begin{equation}
 \dot{\bm{u}}=-\Gamma\nabla_{\bm{u}} {\cal H} \ .
 \label{eq:gradientflow}
\end{equation}
For fixed input and weights,
\begin{equation}
 \frac{d{\cal H}}{dt}
 =-\Gamma\|\nabla_{\bm{u}}{\cal H}\|^2\leq0.
 \label{eq:lyapunov}
\end{equation}
Hence {\cal H} is a Lyapunov function for this smooth inference dynamics. The dynamics need not find a global minimum; the settled state can
depend on the initial condition.

Define the diagonal matrices
\(J_\phi=\diag(\phi'(u_i))\) and
\(J_f=\diag(f'(h_i))\).
Differentiating the two errors gives
\begin{equation}
 \frac{\partial{\bm{\varepsilon}}_x}{\partial\bm{u}}
 =I-J_fWJ_\phi,\qquad
 \frac{\partial{\bm{\varepsilon}}_s}{\partial\bm{u}}=-CJ_\phi \ .
\end{equation}
Consequently,
\begin{equation}
 \dot{\bm{u}}
 =\Gamma\left\{
 -\Pi_x\bm{\varepsilon}_x+
 J_\phi\left[
 W^{\mathsf T}J_f\Pi_x\bm{\varepsilon}_x+C^{\mathsf T}\Pi_s\bm{\varepsilon}_s
 \right]\right\}\ .
 \label{eq:inference}
\end{equation}
The first contribution reduces internal errors through the Laplacian
and the on-site term. The remaining contributions account for how a
change in neuronal activity alters the internal and sensory predictions.
For the symmetric recurrent weights used here,
\(W^{\mathsf T}=W\). 

In a spike-based implementation, the forward signal remains
\(x_i=\Theta(u_i-\tau)\), while \(J_\phi\) in
Eq.~\eqref{eq:inference} is replaced by
\begin{equation}
 J_{\mathrm{reg}}={\rm diag} \ \left[g_{\mathrm{reg}}(u_i-\tau)\right]\ ,
 \qquad
 g_{\mathrm{reg}}(z)= {1\over \sqrt{2\pi \gamma^2}}
\  {\rm exp}\left[-\frac{z^2}{2\gamma^2}\right].
 \label{eq:surrogate}
\end{equation}
where the limit $\gamma^2 \to 0$ has to be taken at the end of the computation. 

\subsubsection{Slow learning with discrete chemical couplings}
\label{subsec:learning}

After the fast variables have relaxed, the adaptive weights change.
During each weight update, {\bf u} and {\bf x} are held fixed.
Write
\begin{equation}
 \mathbf{r}=\Pi_x{\mathbf{\varepsilon}_x}\ ,\qquad \mathbf{e}=\Pi_s{\mathbf{\varepsilon}_s} \ .
 \label{eq:re}
\end{equation}
and define \(w_{\{i,j\}}\) for a shared undirected weight representing both \(W_{ij}\) and \(W_{ji}\).
Direct differentiation then yields
\begin{align}
 \frac{\partial {\cal H}}{\partial w_{\{i,j\}}}
 &=-f'(h_i)r_i x_j-f'(h_j)r_j x_i,
 \label{eq:gradW}\\
 \frac{\partial {\cal H}}{\partial C_{ai}}
 &=-e_a x_i.
 \label{eq:gradC}
\end{align}
The learning drives are therefore
\begin{align}
 G_{\{i,j\}}^W
 &=\eta_W\gamma_{ij}
 \left[f'(h_i)r_i x_j+f'(h_j)r_j x_i\right],
 \label{eq:driveW}\\
 G_{ai}^C&=\eta_C e_a x_i,
 \label{eq:driveC}
\end{align}
where \(\eta_W,\eta_C>0\), and \(\gamma_{ij}\geq0\) allows
edge-dependent plasticity. The baseline is \(\gamma_{ij}=1\); however we leave open a possible Ollivier curvature-dependent extension 
\(\gamma_{ij}=\gamma(\kappa_{ij})\).
Since 
\begin{equation}
 r_i=\beta\sum_{j\sim i}
       (\varepsilon_i^x-\varepsilon_j^x)
       +\mu\varepsilon_i^x
\end{equation}
depends only on the local error and neighbouring errors, the learning rule is local: each weight update depends only on neuronal activities and prediction errors at the connected vertices and their immediate neighbours.

A continuous gradient step would violate the finite resolution of the
weights. Instead, each adaptive coupling \(w\) attempts a hop to an
adjacent allowed value:
\begin{equation}
 \Delta w=
 \begin{cases}
 \delta\,\ {\rm sign}\left(G\right)\ ,&
 \text{with probability }p=\min(1,|G|/\delta)\ ,\\
 0,&\text{with probability }1-p\ .
 \end{cases}
 \label{eq:hop}
\end{equation}
where $G=G^W$ for a recurrent weight and $G=G^C$ for a sensory readout weight. 
An attempted hop outside \(\Omega\) is rejected. Away from the
boundaries and for \(|G|\leq\delta\),
\begin{equation}
 {\mathbb E} [\Delta w]=G.
 \label{eq:meanstep}
\end{equation}
The gradient controls the probability of a discrete change rather than an arbitrarily precise synaptic value. No hidden continuous weight is needed. Note that, for finite \(\delta\), individual updates need not decrease ${\cal H}$, although their mean follows the gradient (for sufficiently small learning drives away from the weight boundaries).

Finally, across successive presentations, the weights adapt to reduce prediction errors over the whole input ensemble.

\subsection{Influence of network criticality on learning and thinking}

The network structure shapes information processing through the Laplacian precision matrix that weights internal prediction errors. Here we derive how criticality of the network crucially affects both learning and thinking.

The starting point is the internal Hamiltonian 
\begin{equation} 
{\cal H} ={1\over 2} \boldsymbol{\varepsilon}_{\rm x} ^{\rm T}\Pi_x \boldsymbol{\varepsilon}_{\rm x} \ ,
\label{intham}
\end{equation}
where $\boldsymbol{\varepsilon}_{\rm x}$ is the vector of internal errors and 
\begin{equation}
\Pi_{\rm x} = \beta L + \mu I \ ,
\label{intprec} 
\end{equation}
is the precision matrix. Here $L= 4I-A$ ($I$ identity matrix, $A$ adjacency matrix) is the Laplacian of the 4-regular network and $\mu <<1/N$ guarantees the absence of a zero mode without disturbing substantially the other eigenvalues in a finite system. 

We first introduce the eigenvalues $\lambda_a$ and eigenvectors $v_a$ of the graph Laplacian,
\begin{equation}
L v_a = \lambda_a v_a \ .
\label{inteigen}
\end{equation}
We now expand the errors in terms of the eigenvalues,
\begin{equation}
\boldsymbol{\varepsilon}_{\rm x} =\sum_a \varepsilon_a v_a \ ,
\label{exp}
\end{equation}
which allows to reformulate the internal Hamiltonian as
\begin{equation}
{\cal H} = {1\over 2} \sum_a \left( \mu + \beta \lambda_a \right) \varepsilon_a^2 \approx {\beta \over 2} \sum_a \lambda_a  \varepsilon_a^2\ ,
\label{fouint}
\end{equation}
for $\mu \ll \beta \Lambda_2$. 

The distribution of eigenvectors and the spectrum determine what is learned and how. Let us begin with the extreme case of a square torus lattice of $N=L \times L$ nodes, the symmetric ground state of the network model. In this case, the eigenvalues are given by 
\begin{equation} 
\lambda_{m,n} = 4\left( {\rm sin^2} {\pi n\over L} + {\rm sin^2} {\pi m \over L} \right) \ ,
\label{eigenvaltor}
\end {equation}
with integer $n$ and $m$, which approach continuum phonons
\begin{equation}
\lambda_{\bf k} = {4\pi^2 \over N} |{\bf k}|^2 \ ,
\label{phon}
\end{equation} 
with ${\bf k} = (n,m)$, for $n,m \ll L$. 
The corresponding eigenvectors are 
\begin{eqnarray}
v^{\rm s}_{n,m} &&\propto {\rm cos} \left( {2\pi \over L} (nx+my) \right) \qquad ({\rm symmetric}) \ ,
\nonumber \\
v^{\rm a}_{n,m} &&\propto {\rm sin} \left( {2\pi \over L} (nx+my) \right) \qquad ({\rm antisymmetric}) \ .
\label{eigevector}
\end{eqnarray}
For $\lambda \ll 1$ the eigenvectors embody highly structured extended waves. Large eigenvalues, instead, encode small spatial scales. 

Let us focus for a moment on the long wavelength regime $\lambda \ll 1$ and let us count the number $N_< (\lambda)$ of eigenvalues smaller than $\lambda$. These lie inside a disk $k^2 = |{\bf k}|^2 < \lambda$ in ${\bf k}$ space, with area $\pi \lambda$. The density of points in this disk is $(L/2\pi)^2$ and therefore 
\begin{equation}
N_< (\lambda) \approx \left( {L\over 2\pi} \right)^2 \pi \lambda = {N\over 4\pi} \lambda \ .
\label{integrated}
\end{equation}
Correspondingly, the normalised (per eigenvalue) spectral density is
\begin{equation}
\rho (\lambda) = {1\over N} {dN\over d\lambda} \approx {1\over 4\pi} \ ,
\label{normdens}
\end{equation}
is constant in the small $\lambda$ regime. The scaling of the spectral density in this regime defines the spectral dimension $d_s$ via
\begin{equation}
\rho (\lambda) \sim \lambda^{d_s/2 -1} \ ,
\label{specdim}
\end{equation}
for $\lambda \to 0^+$ in the infinite graph limit $N\to \infty$.
The constant spectral density corresponds to the spectral dimension $d_s=2$ of the lattice torus. 

To proceed let us consider the approximation of fixed membrane attractors $\hat {\bf u}$ by neglecting the dependence $\hat {\bf u} ({\bf u})$ in the learning dynamics. In this case this simplifies to 
\begin{equation}
\dot {\boldmath \varepsilon} = - \beta L \ {\boldmath \varepsilon } \ ,
\label{approxdyn}
\end{equation}
and the size of the eigenvalues sets the time scale $\tau_a$ on which spatial resolutions corresponding to eigenvectors $v_a$ are learned as
\begin{equation}
\tau_a = {1\over \beta \lambda_a} \ .
\label{timescale}
\end{equation}
Fine details are learned fast but the ``big picture" very slowly. Actually, spectral dimension $d_s=2$ has a dramatic consequence, because not only the long wavelength modes are slow to be learned but because there are a lot of them. To see this let us compute the average learning time $\langle \tau \rangle $ of the network,
\begin{equation}
\langle \tau \rangle \sim \int_0^{\lambda_0} d\lambda \ \rho(\lambda) {1\over \beta \lambda} = {1\over \beta} \int_0^{\lambda_0} d\lambda \ \lambda^{d_s/2-2} \ ,
\label{ave}
\end{equation}
where $\lambda_0$ is an upper cutoff up to which the constant spectral density is a good approximation. This integral converges in the infrared only for $d_s > 2$; for $d_s=2$ it is logarithmically divergent. So a geometric lattice with too many recurrent loops will typically take an infinite time to learn all large wavelength features. For learning times $\langle \tau \rangle = O(1)$ a larger spectral dimension is needed. 

Let us now focus on the opposite case of 4-regular random graphs. In this case the spectrum develops a gap and takes the Kesten-McKay form \cite{kesten, mckay}, with spectral density 
\begin{equation}
\rho(\lambda) = {2\sqrt{12-(4-\lambda)^2} \over \pi \left( 16-(4-\lambda)^2 \right)} \ ,
\label{kesten}
\end{equation}
on the finite support $[4-2\sqrt{3}=0.536, 4+2\sqrt{3}= 7.464]$. Of course, there is the usual zero mode and, if the graph is bipartite, one of the bulk eigenvalues is lifted to the value $\lambda =8$. The gap implies that the spectral dimension of a random regular graph is $d_s = \infty$. 
So, in this opposite extremal situation the learning is fast. However, for large random regular graphs, the non-trivial eigenvectors are completely delocalised and behave locally as Gaussian random waves \cite{backhaus, huang1, huang2}. Thus, although the finite spectral gap allows rapid learning, the corresponding learned modes carry essentially random, non-geometric features rather than an organised representation.

Suppose now the network has learned a certain number of patterns and consider the process of thinking, i.e. the wandering of the network from one attractor to another with clamped sensory input. For this we add to the dynamics a white noise term $\eta (t)$ with a temperature $T$, described by the Langevin equation
\begin{equation}
\dot {\boldsymbol{\varepsilon} }= - \beta L \ \boldsymbol{\varepsilon } +\sqrt{2T} \eta (t)\ .
\label{langevin}
\end{equation}
The stationary distribution of spontaneous errors around an attractor at temperature $T$ is then the Boltzmann distribution
\begin{equation}
P(\boldsymbol{\varepsilon}) \propto {\rm exp} \left(-{\beta \over 2T} \boldsymbol{\varepsilon}^{\rm T} L \boldsymbol{ \varepsilon} \right) \ .
\label{boltz}
\end{equation}
In this regime the network becomes a physical sampler of its own learned model. 

Using again the decomposition into eigenmodes we obtain, for each eigendirection, the Gaussian distribution
\begin{equation}
P(\varepsilon_a) \propto {\rm exp} \left( -{\beta \over 2T}\lambda_a  \varepsilon_a^2 \right) \ ,
\label{gaussian}
\end{equation}
which implies, for each non-zero eigenvalue, a variance
\begin{equation}
\langle \varepsilon_a^2 \rangle = {T\over \beta \lambda_a } \ .
\label{var}
\end{equation}
The soft modes of the lattice network lead to very large fluctuations. As in (\ref{ave}), the constant spectral density of these soft modes causes a logarithmically diverging average fluctuation
\begin{equation}
\langle  \langle \varepsilon^2 \rangle \rangle \propto {T\over \beta} {\rm log}\ N
\label{avefluct}
\end{equation}
Therefore, long wavelength attractors of the lattice model cannot remain localised, thermal fluctuations produce unbounded logarithmic wandering which prevent sustained coherent thought processes. 

On the contrary, the spectral gap of random networks removes arbitrarily soft modes so that attractors remain localised. In this case, however, it is the eigenvectors that encode delocalised, essentially random features. 

Contrary to these extreme behaviours, in the critical region, the spectral dimension of the network is larger than 2, as shown in Fig. \ref{figfive}, guaranteeing both finite average inference times and finite fluctuations when operating under noise with clamped sensory input. 

Noise allows the network to move between learned patterns. One can ask two questions: how far can it move along a soft mode, and how often does it cross the barrier? The answer to these questions leads to the expected jump distribution between learned patterns in noisy operation. To compute this distribution, we use the mean barrier to estimate distances, then allow barrier heights to vary to calculate escape rates.

For a displacement $r$ along a mode with eigenvalue $\lambda$, the energy near the attractor is 
\begin{equation}
V_\lambda(r)\simeq\frac{\beta\lambda}{2}r^2.
\end{equation}
Let $B_0$ be the mean barrier height. The distance $r_b$ to the basin boundary is then
\begin{equation}
r_b\simeq\sqrt{\frac{2B_0}{\beta\lambda}}.
\end{equation}
Assume now that the next accessible pattern lies at a distance $\ell\simeq\eta r_b$, with $\eta$ having no systematic dependence on $\lambda$. Then
\begin{equation}
\ell=C\lambda^{-1/2}\ ,\qquad C=\eta\sqrt{\frac{2B_0}{\beta}}\ .
\end{equation}
Thus, softer modes can connect more distant patterns, where distance, here means a measure of difference in eigenspace, i.e. between whole patterns, not separation on the graph. For patterns $u^{(A)}=\sum_a c_a^{(A)}v_a$, labeled by boldface characters $(A), (B), \dots$, the distance $D_{AB}$ is defined by
\begin{equation}
D_{AB}^2=\|u^{(B)}-u^{(A)}\|^2
=\sum_a\left(c_a^{(B)}-c_a^{(A)}\right)^2.
\end{equation}
For a transition along one mode, $D_{AB}\simeq\ell$.

The number $n(\ell)$ of modes reaching distances between $\ell$ and $\ell + d\ell$ can be computed using 
\begin{equation}
n(\ell)d\ell\propto\rho(\lambda)|d\lambda| \ ,
\end{equation}
where the absolute value makes the count positive. 
Using $\lambda=C^2/\ell^2$, we obtain
\begin{equation}
n(\ell)\propto\ell^{-(d_s+1)} \ .
\end{equation}
This, however, counts only possible transitions; it does not yet tell us how often they occur.

To estimate the escape rate we must take into account that the barriers need not all be equal $B_0$. Let $P(B\mid\lambda)dB$ be the fraction of available escape paths along modes of stiffness $\lambda$ with barriers between $B$ and $B+dB$:
\begin{equation}
\int_0^\infty P(B\mid\lambda)dB=1.
\end{equation}
This counts available paths before weighting them by how often they are crossed. For simplicity, we shall use the same attempt frequency $\nu_0$ for every path. The escape rate over a barrier $B$ is given by the usual thermal activation
\begin{equation}
k(B)=\nu_0 e^{-B/T}\ ,
\end{equation}
which is appropriate when escape is rare compared with motion inside a basin. Note that positing a common attempt frequency is a dynamical approximation to make computations tractable, not a consequence of the Laplacian spectrum.

Averaging over available barriers at fixed $\lambda$ gives the $\lambda$-dependent escape rate 
\begin{equation}
\overline{k}(\lambda)=\nu_0 F(\lambda)\ ,\qquad
F(\lambda)=\int_0^\infty P(B\mid\lambda)e^{-B/T}dB\ .
\end{equation}
The factor $F$ measures how easy it is to escape along a given mode. Lower barriers contribute much more because the barrier enters an exponential. 

In essence, we have used a mean barrier height to compute distances but a distribution of barriers to estimate escape rates. This, however, is justified in the regime of low temperatures and for not too wide barrier distributions. Indeed, the distance estimate depends on $\sqrt B$, while the rate depends on $e^{-B/T}$. For a small change $\Delta B$, we have 
\begin{equation}
\frac{\Delta\ell}{\ell}\simeq\frac{\Delta B}{2B_0},
\qquad \frac{k(B_0+\Delta B)}{k(B_0)}=e^{-\Delta B/T}.
\end{equation}
When $T\ll B_0$, variations can be small compared with $B_0$ but large compared with $T$. They then change distances only slightly while strongly changing escape rates. 

Assume now that attractors offer comparable sets of escape paths. The number of escape events using an eigenvalue interval is then proportional to $\rho(\lambda)\overline{k}(\lambda)d\lambda$. Using $\ell = C\lambda^{-1/2}$ we can translate this into the number of escape events in an interval distance $d\ell$ at $\ell$, i.e. the probability distribution of jumps of length $\ell$,
\begin{equation}
p_\ell(\ell) \propto\ell^{-(d_s+1)}
F\!\left(\lambda\right)\ .
\end{equation}

Let us now assume a model 
\begin{equation}
F(\lambda)\propto\lambda^{-q}\ .
\end{equation}
for barrier statistics. In this model, positive $q$ means that soft modes have more favourable barriers, which is the typical situation. Substitution gives
\begin{equation}
p_\ell(\ell)\propto\ell^{-1-\alpha}\ ,\qquad
\alpha=d_s-2q\ .
\end{equation}
For $0<\alpha<2$, an ideal unbounded distribution has divergent variance; independent symmetric jumps with this tail have an $\alpha$-stable L\'evy distribution. For $\alpha>2$, the variance is finite, but the tail still decays as a power. 
For any modest positive $q<1$, which is a very plausible range, the interval
\begin{equation}
2 < d_s < 2+2q \ ,
\label{levy}
\end{equation}
leads to finite learning times, finite fluctuations and jump distributions between learned patterns in the basin of attraction of L\'evy stable distributions. 

\section{Conclusion}\label{sec13}

We have presented a toy model of a critical ``nervous system", poised at a structural phase transition between a highly recurrent (large-world) and a random (small world) network architecture, combining thus many loops with long connections between distant regions. We have shown, within plausible analytical approximations, that a predictive-coding-like information processing model on this structure leads to optimal learning and thought processes and to a L\'evy stable distribution of jumps between attractors, a feature we have identified with creativity. We posit that criticality of the network architecture is an essential feature of intelligent behaviour. In a forthcoming publication we shall present a study of the dynamical inference and learning processes. 

\bmhead{Acknowledgements}
We acknowledge Claude Fable 5.1 for the numerical simulations and the resulting plots in this manuscript.

\section*{Declarations}

\begin{itemize}
\item This work is funded by the European Union's Horizon Europe Framework Program (HORIZON) under the ERA Chair scheme with grant agreement no. 101087126. 
\item The authors declare no competing interests.
\item Ethics declarations: not applicable. This study did not involve human participants or animals.
\item No public datasets were used. 
\item Materials availability: not applicable. This study did not involve or generate physical materials.
%\item The custom code used for the numerical simulations in this study is available from the corresponding author upon reasonable request. 
\item All authors (C.A.T, T.H., M.C.D. and K.J.) contributed equally to the conceptualization, analytical framework and writing of the manuscript. All authors reviewed the results and approved the final version of the manuscript for submission.
\end{itemize}

\noindent

%%===================================================%%
%% For presentation purpose, we have included        %%
%% \bigskip command. Please ignore this.             %%
%%===================================================%%

\bibliography{sn-bibliography}% common bib file
%% if required, the content of .bbl file can be included here once bbl is generated
%%\input sn-article.bbl

\end{document}